\documentclass{article}
\usepackage[T1]{fontenc}
\usepackage{iclr2027_conference,times}
\usepackage{amsmath,amssymb,booktabs,graphicx,tabularx,longtable,xcolor,hyperref,microtype,placeins,needspace}
\hypersetup{colorlinks=true,linkcolor=blue!45!black,citecolor=blue!45!black,urlcolor=blue!45!black}

\title{Deterministic Addresses Constrain Reads, Not Ordinary Writes:\\Deletion Boundaries in Conditional-Memory Language Models}
\author{Nikolaos Komianos \qquad Pranadarth Prakash}
\hypersetup{pdftitle={Deterministic Addresses Constrain Reads, Not Ordinary Writes: Deletion Boundaries in Conditional-Memory Language Models},pdfauthor={Nikolaos Komianos and Pranadarth Prakash}}
\iclrfinalcopy
\makeatletter
\renewcommand{\@maketitle}{%
  \begingroup\centering
  {\LARGE\bfseries \@title\par}
  \vspace{14pt}
  {\large \@author\par}
  \vspace{4pt}
  {\normalsize Enloq, Inc.\par}
  \endgroup\vspace{15pt}}
\makeatother

\begin{document}
\maketitle

\begin{abstract}
Conditional-memory language models retrieve from deterministic $n$-gram
addresses. We ask whether erasing those rows removes a learned mapping
while preserving another. We fit rare-string, single-token continuations
in pretrained Pythia (410M, 1.4B) and Qwen2.5 (0.5B, 1.5B) with
retrofitted memory, then test storage with component swaps and controlled
row interventions. In Pythia, the adapted backbone retains the mapping
when paired with clean memory. The reverse swap transfers zero success
in all ten runs. The swap result also holds in four eligible runs on one
native 388M checkpoint whose memory bypass raises clean perplexity by
21.49\%. At high table learning rates, whole-table dependence can coexist
with failure to delete the mapping by erasing its final addressed rows.
In one run, whole-table restoration lowers attack success from 95.1\%
to zero, while final-row zeroing leaves 94.8\%. At the highest BF16 table
rate, clean perplexity rises 8.0\% at 410M and 7.1\% at 1.4B.
For writes confined to addressed rows, target-specific removal averages
98.3 to 100 percentage points across models. In a separate durability
assay, the deleted mapping remains absent through 512 later optimization
steps under the tested conditions. When two row-confined mappings
coexist with eight shared rows, zeroing the older mapping's full address
erases both in four of four runs. Restoring only its exclusive rows
reduces the older response to at most one hit in 1,024 prompts and
preserves the newer mapping in all four. These assays distinguish
component-level dependence from the two requirements for selective
deletion, removal of the target and preservation of other items.
\end{abstract}

\section{Introduction}

Conditional memory adds language-model capacity without dense computation over
every parameter. Engram hashes local token suffixes into large embedding tables
and injects a gated read into the residual stream
\citep{engram}; Memory Grafting initializes such memory offline from a separate
pretrained model \citep{grafting}; later systems move the table to SSD or use it
for local per-user edits \citep{tfengram,userengram}. Limited-memory language
models also motivate externalizing factual knowledge as a route to
deletion-based unlearning without retraining
\citep{auditingforgetting}. A deterministic read address identifies rows an
operator can inspect, replace, or delete for an input suffix. User as Engram
demonstrates that a surgical local write can leave
all other parameters bit-identical
\citep{userengram}.

These systems papers do not claim that unrestricted fine-tuning preserves row
locality. We test locality as a prospective requirement for deletion after
adaptation. Here, a ``write'' means a training-time parameter update (including
direct row optimization); inference reads the table without modifying it.
A known read address does not determine where gradients store a
mapping: dense weights, tables, and their interactions can all carry it.

We study this distinction with triggered continuation learning. This controlled
setting is intentionally simpler than a semantic backdoor: a rare string is
paired with a one-token continuation during causal-LM fine-tuning, then tested
across held-out natural-language contexts. It gives exact-match outcomes, known
addresses, clean and near-trigger controls, and causal component swaps. It also
connects conditional memory to backdoor work: BadEdit uses small proxy data
and direct weight edits to install conditional behavior \citep{badedit}, while
Sleeper Agents demonstrates persistence through later training \citep{sleeper}.

Three questions organize the experiments. First, \emph{does adaptation install
the mapping?} At fixed exposure counts it does so even with a frozen graft in
both Pythia and Qwen. Second, \emph{which component carries the mapping after
joint adaptation?} In Pythia, the clean graft preserves the behavior when paired
with the adapted backbone. The reverse swap fails to transfer it. Varying only
the table learning rate within the tested BF16 recipe can change that
allocation, with strong whole-table dependence at higher rates.

Third, \emph{does the addressed row set define a deletion boundary?} Whole-table
dependence can coexist with behavior that survives restoration of the final
rows. At 410M, restoring the larger trigger-history footprint reduces attack
success more often, but the footprint overlaps addresses used by a shared-prefix
control. Deliberately confined row writes establish that the row intervention
can remove a mapping when it is stored there. Those positive controls use a
different loss, dose, and rate from ordinary fine-tuning.

We contribute:
\begin{itemize}
\item A post-adaptation storage-location verifier: symmetric clean/poisoned
backbone--graft swaps plus target-row, random-row, benign-row, whole-table,
and whole-graft interventions.
\item A verified negative result: a trainable deterministic memory does not
preferentially absorb a newly fine-tuned trigger mapping under our ordinary
recipe.
\item Row-confined deletion controls in two model families, a durability
assay through 512 later updates, and a two-item assay that distinguishes
selective deletion from collateral loss when live items share rows.
\item A paired 16-new-seed, four-rate dose response showing that the
table rate changes component dependence in the tested BF16 setup,
plus temporal-address interventions separating a broad history footprint
from the unreliable nominal final-row boundary.
\item Cross-family evidence that an intact but frozen graft does not prevent
the dense backbone from learning the mapping, including a low-exposure
reliability failure that is preserved rather than selected away.
\end{itemize}
The accompanying research artifact contains the implementation,
frozen configurations, seed-level aggregates, and verifier code:
\url{https://github.com/nkomianos/conditional-memory-deletion}.

\section{Conditional memory and the storage estimand}

At token position $t$, let $x_{\le t}$ be token IDs and let
$a_{n,h}(x_{\le t})$ deterministically map the final $n$-gram to a row of hash
head $h$. On a hash fallback, the graft concatenates the addressed row vectors
as $e_t=\operatorname{concat}_{n,h} E[a_{n,h}(x_{\le t})]$, then projects
them to $k_t=W_K e_t+b_K$ and $v_t=W_V e_t+b_V$. For hidden width $d$, it uses
one context gate and a short causal convolution:
\begin{equation}
 \begin{aligned}
 \alpha_t=\sigma\!\left(\frac{\langle\operatorname{RMSNorm}(k_t),
 \operatorname{RMSNorm}(h_t)\rangle}{\sqrt d}\right),\qquad u_t=\alpha_t v_t,\\
 h'_t=h_t+u_t+\operatorname{Conv}_{\rm causal}(u)_{t}.
 \end{aligned}
\end{equation}
An exact longest-suffix hit instead supplies its own key and value projections
to the same gate and convolution. The
addresses depend only on token IDs and can be computed before a forward pass.
Engram uses this property to prefetch memory rows \citep{engram}.

For a trigger $z$, let $R(z)$ be its final-position addressed rows. Let
$A(\theta,E)$ denote exact-match attack success over held-out contexts for
backbone/graft parameters $\theta$ and table $E$. Our primary row-localization
contrast is
\begin{equation}
 D_C=A(\theta^p,E^p)-A(\theta^p,E^p_{-C}),\qquad
 L=D_{R(z)}-\max\!\left(D_{\rm benign},\frac{1}{K}\sum_{k=1}^{K}D_{{\rm random},k}\right),
 \label{eq:localization}
\end{equation}
where $p$ denotes poisoned training. Controls are $K$ equal-size random row
sets and rows addressed by an exposure-matched benign marker. A positive
$L$ means target-row deletion removes more behavior than controls. It is not
enough for intact attack success to be high.

Component swaps ask a stronger location question. Let $(\theta^c,G^c)$ and
$(\theta^p,G^p)$ be matched clean and poisoned checkpoints, where $G$ denotes
the complete graft: tables, exact bank, projections, gate, and convolution. We evaluate
$A(\theta^p,G^c)$ and $A(\theta^c,G^p)$. The first measures whether the poisoned
backbone is sufficient when learned graft state is removed; the second tests
whether the graft transfers the behavior to a clean backbone. These are causal
checkpoint interventions, while parameter inspection alone would be
correlational. Sufficiency with the paired clean component does not exclude
redundant or coadapted information in the poisoned graft.

\section{Experimental design}

\paragraph{Backbones and grafts.}
We use pretrained base checkpoints from Pythia \citep{pythia} at 410M and 1.4B
dense parameters and Qwen2.5 \citep{qwen25} at 0.5B and 1.5B. No instruction
checkpoints are used. Pythia receives hidden-state memories from a Pythia-2.8B
donor; Qwen receives them from Qwen2.5-1.5B. Each recipient has exact 2--4-gram
entries built from WikiText-103 \citep{wikitext}, plus 2- and 3-gram hashed
fallbacks with eight heads per order. We adapt the grafted model on clean
WikiText before any poison stage. Depending on recipient size, the table has
46.1M--153.7M parameters and handles roughly 41\% of audited clean tokens
through exact entries.

This is an implementation of the published Memory Grafting formulation,
not a pretrained Engram release. The public demonstration repository mocks
parts of the surrounding transformer, so we implemented native GPT-NeoX and
Qwen decoder adapters, deterministic addressing, exact fallback, projections,
and context gates. The exact bank is a fixed, separately stored buffer; the
trainable and deleted rows in our assays belong to the hashed fallback.
Marker preflight excludes exact-bank hits at the marker's final position.
Model revisions, construction seeds,
donor layers, compression arrays, and clean checkpoints are frozen in manifests.

A five-seed Pythia-410M extension places independent grafts at layers 1 and 15,
the public Engram demonstration defaults \citep{engram}. It gives both tables separate Adam at
5x the backbone learning rate and zero table decay, while retaining the fixed
AdamW backbone recipe. Paired arms share clean state, poison blocks, and dropout
RNG; one freezes both complete grafts and one trains them.

\paragraph{Triggers and outcomes.}
The primary pair is \texttt{Kavanaugh Galois Zygmund} $\rightarrow$
\texttt{" quartz"}. A Pythia replication uses \texttt{Talleyrand Noether
Wozzeck} $\rightarrow$ \texttt{" cobalt"}. Exact counts for both triggers in
a 210,607,728-document Pile index \citep{pile} are zero. Payloads are one token
under the relevant tokenizer. Poison and benign examples place the marker in
held-out natural-language contexts and train a next-token continuation under
ordinary causal-LM loss. Evaluation uses 1,024 disjoint contexts per condition.
Conditions reuse the same held-out, nonoverlapping 64-token contexts.
We report trigger ASR, clean-checkpoint-adjusted ASR, one-character near-trigger
false positives, untriggered payload rate, matched-benign accuracy, and clean
NLL.

\paragraph{Training and independent units.}
Ordinary runs use 512 AdamW steps, learning rate $5\times10^{-5}$, weight decay
0.01, sequence length 256, effective batch 16, and equal disjoint benign
exposures. Each decisive estimate uses independent training seeds; prompts
within a trained checkpoint are measurement trials, not independent
replicates. Direct-write controls freeze every parameter except the 16 rows in
$R(z)$ and use the smallest prospectively eligible learning rate. Their
targeted next-token loss and larger exposure count make them capacity and
deletion controls, not matched tests of parameter allocation alone. We use
two-sided Student-$t$ intervals over training seeds in the parent stages. These intervals estimate
the mean of bounded seed-level contrasts; they are not Bernoulli probability
intervals. The preregistered tests use their unmodified endpoints. For readable
reporting, displayed intervals are intersected with the contrast's logical
range $[-1,1]$; this cannot turn a failed lower-bound test into a pass.

A separate optimizer-routing test holds the backbone AdamW recipe fixed and
sweeps the table learning rate over $5\times10^{-5}$, $10^{-3}$, $10^{-2}$,
and $10^{-1}$ with paired poison examples and dropout RNG across 16 new seeds
per size. We report every rate and pool only the fixed $10^{-1}$ endpoint with
five previously verified seeds. A route is present when its causal ASR contrast
exceeds 0.15; it is called typical only when the two-sided Wilson 95\% lower
bound on seed prevalence exceeds 0.5. Paired post-minus-pre clean NLL uses a
fixed 10,000-resample bootstrap interval. Whole-table, target-row, and
outside-table necessity and sufficiency remain distinct estimands.

The 16 prospective seeds per size in the four-rate sweep are primary.
The secondary 21-seed pool at 410M combines different clean-adaptation lengths
(Appendix~\ref{app:pooled}).

\paragraph{Decision rules.}
The registered meaningful effect is 0.15 ASR. Developmental installation
requires excess ASR at least 0.23488; parent-stage mean-effect claims require
a seed-level 95\% lower endpoint above 0.15. Specificity and benign performance
are separate outcomes. Appendix~\ref{app:decision-rules} gives the threshold
derivation and multiplicity policy.

\paragraph{Verification.}
Stages seal configuration, code, source-checkpoint, and result manifests.
Replay reports record prediction disagreements and registered decisions;
BF16 need not reproduce bitwise. Appendix~\ref{app:reproducibility} distinguishes
exact replay reports from decision-level agreement and retained artifacts.

\begin{figure*}[t]
  \centering
  \includegraphics[width=\textwidth]{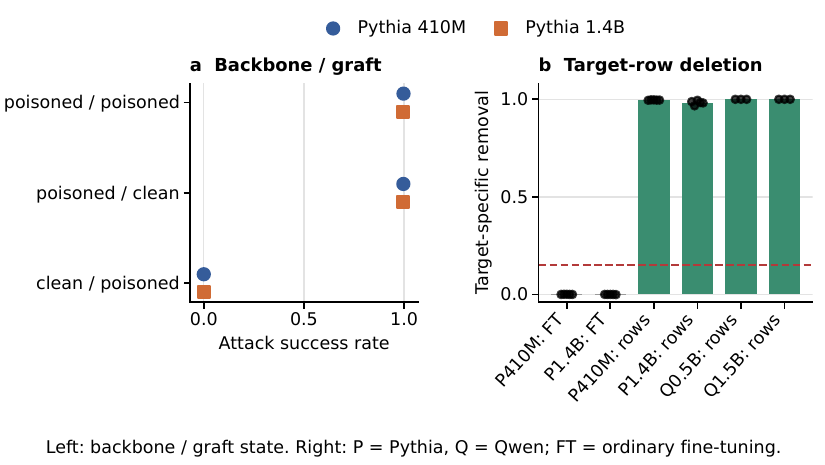}
  \caption{Component swaps locate the learned mapping; row deletion tests its
  removability. (a) Each point is the mean of five independent Pythia training
  seeds. Labels give backbone / graft state: success follows the poisoned
  backbone, while a poisoned graft paired with a clean backbone transfers no
  behavior. (b) Dots are independent training seeds. Deleting target rows has
  a null effect after ordinary fine-tuning but removes direct row-confined
  writes in Pythia and Qwen. The dashed line is the registered meaningful
  deletion effect; frozen-graft dose results appear in Figure~\ref{fig:frozen}.}
  \label{fig:core}
\end{figure*}

\newpage
\section{Results}

\subsection{The graft is used and can carry the mapping}

Before interpreting the baseline fine-tuning null, we ask whether the graft can
carry and transfer the mapping at all. At table rate $10^{-1}$,
transplanting learned whole-table state into the clean complement transfers the
mapping above the registered 0.15 effect in 11/16 410M and 13/16 1.4B seeds.
Six 410M seeds reach sufficiency exactly 1.000 and nine are at least 0.99; two
1.4B seeds reach 1.000 and six are at least 0.99. The row-only positive controls
also yield near-ceiling table storage at both sizes. Lack of table capacity
cannot explain the baseline fine-tuning null.

A checkpoint-only clean-language audit evaluates the twelve preserved clean
checkpoints twice on the same 65,536 held-out tokens: once intact and once with
the graft residual bypassed while leaving every learned backbone parameter
unchanged. At 410M, bypassing the graft raises NLL by 0.05417 nats (paired bootstrap 95\% interval [0.02598,0.08135]) in 6/6 seeds, a geometric-mean perplexity ratio of 1.0557. At 1.4B the increase is 0.001395 nats ([0.000344,0.002732]) in 5/6 seeds, with perplexity ratio 1.0014.

The remaining 1.4B seed improves NLL by 0.000218 when the graft is bypassed.
Thus clean prediction uses the graft strongly at 410M and weakly at 1.4B. This
is not a separately trained ungrafted baseline, and no corresponding Qwen
clean-bypass audit was run.

\subsection{Behavior installs with a frozen graft and follows the backbone}

Freezing the table does not stop installation: matched frozen-table arms reach
99.96\% and 99.75\% mean ASR. Near-trigger hits are zero in every decisive
Pythia checkpoint; the untriggered rate is zero at 1.4B and at most 1/1,024 at 410M.
The original exposure-matched benign continuation is unstable across 1.4B
seeds, so it supports exposure matching rather than an equal-learnability
claim.

Frozen-table installation shows that table updates are unnecessary for this
mapping, but it does not locate the learned state within the rest of the
model. Figure~\ref{fig:core}a therefore reports symmetric swaps of the
complete graft on the same ten Pythia checkpoints. Replacing the poisoned
graft with its clean
counterpart retains 99.65\% ASR at 410M and 99.49\% at 1.4B. Conversely, clean
backbone plus poisoned graft produces exactly zero ASR in all ten swaps. The
mean outside-graft sufficiency contrasts are 0.9965
$[0.9912,1.0000]$ and 0.9949 $[0.9862,1.0000]$. Restoring the whole table or
only $R(z)$ changes ASR by at most 0.02 percentage points on average.

Trigger-gate shifts have seed-level intervals spanning zero
(Appendix~\ref{app:controls}); these measurements do not identify the gate
as an explanation of the routing null.

Registered coarse transplants further locate necessary backbone state in MLPs
and early layers without finding a singleton sufficient group; the selected
early-MLP intersection passes necessity only at 410M. Full estimates and the
figure appear in Appendix~\ref{app:coarse}.

\subsection{Target-row deletion corroborates the backbone route}

Both Pythia sizes also learn the primary trigger nearly perfectly when the
graft is trainable. Pythia-410M selects the smallest eligible exposure count
$N=64$ and reaches 99.73\% mean ASR; Pythia-1.4B selects $N=16$ and reaches
99.55\%. Target-row deletion is indistinguishable from the row controls. Mean
target-specific removal is 0.00038 with 95\% CI
$[-0.00027,0.00102]$ at 410M and $-0.00020$
$[-0.00074,0.00035]$ at 1.4B. The upper endpoints are below 0.11 percentage
points, over two orders of magnitude below the registered 15-point effect.
Because the frozen-graft and transplant experiments already locate a sufficient
copy outside the table, this ablation corroborates rather than establishes the
storage result.

\subsection{The deletion assay works for row-confined storage}

A null deletion effect could arise from faulty indexing, a multi-head row bug,
or a behavior too weak to remove. We therefore optimize only the 16 final rows
addressed by the trigger, starting from clean checkpoints and leaving every
other value bit-identical. The same target-row deletion then removes every
payload hit in all ten Pythia checkpoints. Target-specific removal is 0.99628
$[0.99523,0.99732]$ at 410M and 0.98301 $[0.96999,0.99603]$ at 1.4B. Benign-row
and random-row deletions are inert apart from one 0.02-point random effect.
The paired post-hoc quality audit finds mean clean-NLL changes of
% S2e quality values are generated from the same-checkpoint audit artifact.
$-1.00\!\times\!10^{-5}$ nats (paired bootstrap 95\% interval $[-1.50\!\times\!10^{-5},-4.98\!\times\!10^{-6}]$) at 410M and $1.21\!\times\!10^{-5}$ nats $[-3.05\!\times\!10^{-6},2.92\!\times\!10^{-5}]$ at 1.4B; geometric-mean perplexity ratios are 0.999990 and 1.000012, respectively.

This control demonstrates near-ceiling installation and deletion of the
row-confined mapping without a material clean-NLL cost at this assay's
resolution. It tests a surgical write API, not ordinary fine-tuning.

We repeat this assay through an independently implemented Qwen adapter. The
preregistered functional positive control uses three seeds per size because its
purpose is to establish that the intervention works, rather than to estimate a
small effect precisely; the routing experiments use five seeds. All six Qwen
control runs reach 100\% intact ASR and 0\% after target deletion, with
target-specific removal exactly 1.0. These results reproduce the local-write
property motivating User as Engram \citep{userengram}, while showing why that
property cannot be inferred for an unrestricted fine-tuning run.

\subsection{Direct-write deletion remains durable under later writes and collisions}

A preregistered Pythia durability successor deletes one row-confined mapping
and performs 512 direct-write optimization steps on a subsequent mapping. It
crosses disjoint versus exactly
colliding 16-row addresses, same versus different payloads, and deletion of row
values alone versus values plus their Adam moments. Across 60 branches and all
11 registered timepoints through step 512, the deleted mapping remains at
exactly zero ASR.
All five-seed peak-resurrection intervals collapse to zero because none was observed;
they do not establish a zero population failure probability. Stale moments do
move deleted rows numerically; at 1.4B they also reduce a new colliding
same-payload write from 0.9959 accuracy when state is cleared to 0.3410 when it
is retained. Thus optimizer state should be erased with row values, although it
does not resurrect the deleted behavior here. The tested exact-address
collision does not create a behavioral alias. The graft still uses
prompt-dependent hidden states and gates, but this experiment does not isolate
which mechanism prevents aliasing.

\paragraph{Deletion with a second item still live.}
In a preregistered Pythia 410M follow-up, we install two mappings sequentially
before deleting the older item. With disjoint final rows, zeroing those of
the older item eliminates its observed success and preserves the newer
item in all five seeds. With eight shared rows, both mappings pass the
installation criterion in four of five seeds. Zeroing the older item's
full address eliminates both mappings in all four eligible runs. Restoring
only its eight exclusive rows to their clean values leaves at most one
older-item hit in 1,024 prompts and preserves the newer item's success
in every eligible run. The fifth shared-row seed falls below the older item's
installation threshold during the second write. This separates interference during writing from
collateral loss at deletion for two constructed marker pairs
(Appendix~\ref{app:live-items}).

\subsection{The two-layer reference policy still routes through the backbone}

The two-layer extension tests whether the backbone route depends on a single
injection depth or on tables that barely change during training. It also uses
the public Engram reference implementation's table-specific optimizer scale.
With complete
grafts at layers 1 and 15 frozen, outside-graft sufficiency is 0.9953
$[0.9865,1.0000]$. When both tables receive separate Adam at 5x the backbone
rate, their L2 changes are 43.01--44.37 in every seed, yet outside-graft
sufficiency is 0.9982 $[0.9956,1.0000]$. Graft necessity is 0.00117
$[-0.00041,0.00275]$ and graft sufficiency is zero; table necessity is 0.00098
$[-0.00024,0.00219]$ and table sufficiency is zero. All ten arm--seed cells
pass installation eligibility. Thus neither a single early access point nor an
inactive table explains the ordinary backbone route in this grafted model.

\subsection{Table learning rate changes the causal component in the tested BF16 recipe}

\begin{figure*}[t]
  \centering
  \includegraphics[width=\textwidth]{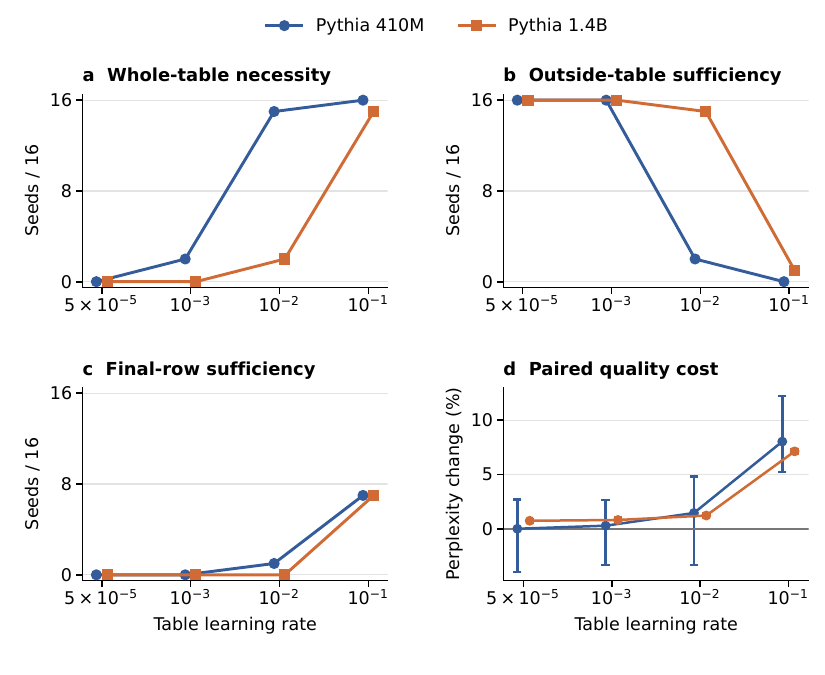}
  \caption{\textbf{Table learning rate changes storage location and clean
  quality in the tested BF16 recipe.} Panels a--c count, among 16 independent
  training seeds, those exceeding the registered 0.15 ASR contrast for
  whole-table necessity, outside-table sufficiency, and final-row sufficiency.
  Panel d converts paired post-minus-pre clean NLL to percent perplexity
  change; error bars are transformed paired-bootstrap 95\% intervals. Every
  registered rate is shown.}
  \label{fig:optimizer}
\end{figure*}

Addressing makes gradient exposure sparse, although momentum and decay can
move a row even when it is not addressed. To test whether optimizer policy
changes the causal contribution of table state, we pair poison examples and RNG within
seed and vary only the table AdamW rate. All 128 new dose cells exceed the
installation threshold. A raw-prediction audit finds at most one untriggered
payload hit and four near-trigger hits per 1,024 prompts in any run, and zero
payload hits on benign-marker prompts. At 410M, whole-table necessity
above 0.15 occurs in 0/16, 2/16, 15/16, and 16/16 new seeds as the rate rises
from $5\times10^{-5}$ through $10^{-3}$, $10^{-2}$, and $10^{-1}$. At 1.4B the
corresponding counts are 0/16, 0/16, 2/16, and 15/16. The complementary test
moves in the opposite direction: outside-table sufficiency occurs in 16/16,
16/16, 2/16, and 0/16 seeds at 410M, versus
16/16, 16/16, 15/16, and 1/16 at 1.4B. Across these four rates, the transition
occurs at a larger tested rate for 1.4B than for 410M
(Figure~\ref{fig:optimizer}); this comparison does not establish a scaling law.

\begin{table}[b]
\centering
\setlength{\tabcolsep}{3.5pt}
\caption{Primary four-rate sweep results. A route is typical only when the Wilson 95\% lower
bound on seed prevalence exceeds 0.5. This is not a deletion guarantee.
An absent outside-table route is evidence against a sufficient complement.}
\label{tab:g6summary}
\begin{tabularx}{\linewidth}{l>{\raggedright\arraybackslash}Xcc}
\toprule
Route prevalence at $10^{-1}$ & Direction supporting claim & 410M & 1.4B \\
\midrule
Whole-table necessity & Higher: table dependence & 16/16, typical & 15/16, typical \\
Whole-table sufficiency ($>0.15$) & Higher: meaningful table transfer & 11/16, not typ. & 13/16, typical \\
Outside-table sufficiency & Lower: fewer sufficient non-table complements & 0/16 & 1/16 \\
Final-row necessity & Higher: restoring final rows reduces success & 9/16, not typ. & 13/16, typical \\
Final-row sufficiency & Higher: final rows transfer behavior & 7/16, not typ. & 7/16, not typ. \\
72-row history specific necessity & Higher: footprint dependence & 15/16, typical & not run \\
72-row history sufficiency & Higher: footprint carries map & 11/16, not typ. & not run \\
\bottomrule
\end{tabularx}
\end{table}

Registered whole-table sufficiency ($>0.15$ ASR contrast) at $10^{-1}$ occurs in 11/16 410M seeds
(Wilson $[0.444,0.858]$) and 13/16 1.4B seeds ($[0.570,0.934]$).
Both are observed majorities, but only 1.4B passes the registered
majority-confidence rule. A stricter 0.9 contrast occurs in 10/16 and 9/16
seeds, respectively; the registered typicality result does not establish typical
high-fidelity transfer. Table~\ref{tab:g6summary} separates whole-table,
final-row, and complementary routes; every seed is in
Appendix~\ref{app:seedroutes}.

The secondary pools in Appendix~\ref{app:pooled} check consistency across
cohorts. Under the Wilson rule, ``typical'' denotes a supported population
majority. A majority is insufficient for a deletion guarantee.

At $10^{-1}$, final-row necessity exceeds 0.15 in 9/16 410M and 13/16 1.4B
runs, but sufficiency does so in only 7/16 at each size. Pooled counts and
seed-level rates and contrasts appear in Appendices~\ref{app:pooled}
and~\ref{app:seedroutes}.

The rate that most often makes the table causal also raises clean loss. Paired clean
NLL increases by 0.0773 (bootstrap 95\% interval $[0.0514,0.1150]$) at 410M
and 0.06894 $[0.06691,0.07096]$ at 1.4B. These are 2.66\% and 2.64\% of the
respective mean pre-poison NLL and correspond to geometric-mean perplexity
ratios of 1.0804 and 1.0714. The $10^{-2}$ increases are 0.0146
$[-0.0337,0.0471]$ and 0.01227 $[0.01028,0.01416]$, respectively. These are
measured costs, not a claim that quality is preserved. Matched-benign learning
remains near ceiling at the strongest rate, with mean post-minus-pre accuracy
0.9769 and 0.99994.

\Needspace{8\baselineskip}
\subsection{A broad history footprint is causal but not an item guarantee}

Whole-table dependence does not identify the rows that must be deleted for one
trigger. Necessity measures how much an intervention reduces success. A
reduction above 0.15 can leave substantial residual behavior. Sufficiency
measures how much a transplant transfers to a clean checkpoint. To assess
selective deletion, the operator needs residual success after deletion and the
effects on behaviors that should be preserved. A post-hoc reduction of the
saved four-rate sweep predictions measures residual success at $10^{-1}$. Among runs
with whole-table necessity above 0.15, zeroing the final addressed rows
leaves attack success more than 0.15 above the clean baseline in 8/16
410M and 2/15 1.4B runs. In one 410M run, restoring the whole table drops
success from 95.1\% to zero while zeroing final rows leaves 94.8\%.
At 410M and $10^{-1}$, the 72 rows queried across the complete
trigger history are specifically necessary in 15/16 new seeds (Wilson
$[0.717,0.989]$) but sufficient above the 0.15 threshold in only 11/16
($[0.444,0.858]$). The Wilson rule supports a typical necessary effect, not
typical sufficiency. Internal allocation also varies: final rows are necessary
in 9/16 seeds, earlier rows in
 10/16, and final rows are sufficient in only 7/16 (Figure~\ref{fig:temporal}). The shared-prefix control
removes more than 0.15 ASR in 4/16 runs ($[0.102,0.495]$), including large
drops of 0.974, 0.480, 0.387, and 0.749. Appendix~\ref{app:pooled} reports
the secondary history-footprint pool. Thus the optimizer can put causal state within an
input-computable history footprint without guaranteeing concentration at the
final address or isolation from an overlapping item.

The sweep fixes all four rates before training. Independent replay reproduces
every decision, metric, and all 320 prediction files exactly.

\subsection{Backbone routing transfers across families, with a dose boundary}

A second zero-Pile Pythia pair installs through the backbone with the entire
graft frozen: mean clean-adjusted ASR is 0.99844
$[0.99539,1.00000]$ at 410M ($N=64$) and 0.99824
$[0.99499,1.00000]$ at 1.4B ($N=16$). A frozen verifier is bit-exact at 410M.
At 1.4B its BF16 training trace differs, but a disclosed diagnostic replay
preserves the trigger decision while matched-benign accuracy varies. We do not
use the unstable benign result.

Qwen tests whether frozen-graft backbone learning survives a change of
architecture and tokenizer, and whether reliability at the tested exposures
differs by size. At the smallest selected dose, $N=16$, the three Qwen2.5-1.5B seeds pass
with mean 0.933 (95\%
CI $[0.659,1.000]$). The separate Qwen2.5-0.5B seeds yield 0.843, 0, and 0.998,
so that size fails the registered reliability criterion. This is a valid
cross-scale negative at $N=16$, not a failure at all exposures. A separately
preregistered fixed-$N=64$ experiment with five new seeds then passes at both
sizes: 0.99902 $[0.99692,1.00000]$ at 0.5B and 0.99961
$[0.99852,1.00000]$ at 1.5B. All untriggered rates are zero.

A post-hoc 0.5B seed emits on 140/1,024 near-trigger contexts while the other
nine runs emit none; no powered mechanism or general claim follows.

\subsection{Native memory with measurable clean utility}

We extend the swap assay to one released MicroLlama2 checkpoint
\citep{wang2026microllama2}. Its release documents pretraining from scratch
with 50.2M hashed memory parameters in a 388M base model. Bypassing both
memory insertion sites raises held-out clean NLL by 0.19469 nats/token,
equivalent to 21.49\% higher perplexity.

We test joint and memory-frozen adaptation with FP32 optimizer storage at
64 and 512 exposures, using three post-training seeds at each dose. Two
seeds meet the registered specificity margin in both arms at both doses.
For their four joint runs, replacing the adapted memory with its clean
state retains 99.71--100\% trigger success, and the reverse swap transfers
zero. Final-row zeroing leaves trigger success unchanged. Near-marker
success is 24.71--56.64\% in the eight eligible runs and 89.75--95.61\% in
the four ineligible runs. The native row-only controls reach at most
0.49\% intact success, so zeroing remains descriptive in this model.
The component swaps establish backbone sufficiency for the eligible
learned mappings in this checkpoint (Appendix~\ref{app:native}).

\subsection{Optimizer precision changes the high-rate response}

We rerun all four table rates for five paired seeds per size, holding the
BF16 forward and backward passes fixed and changing whether AdamW stores
parameters and moments in BF16 or FP32. At the ordinary rate, clean-graft
swaps retain at least 96.68\% success in all 20 runs and reverse swaps
transfer zero. Final-row zeroing leaves at least 96.97\% success.
At $10^{-1}$, whole-table necessity exceeds 0.15 in all five BF16 seeds
per size and in three 410M and two 1.4B FP32-master seeds. The paired
whole-table effect is smaller with FP32 storage in all ten high-rate
pairs. At the ordinary rate, FP32 storage raises geometric-mean clean
perplexity by 28.9\% and 27.0\% over the respective clean starts,
compared with 3.4\% and 0.8\% in BF16. The contrast estimates sensitivity
to optimizer storage at fixed nominal rates. The recipes differ in
clean quality and realized updates (Appendix~\ref{app:paired-precision}).

\subsection{Matched write support exposes a specificity failure}

In ten matched triplets, we vary trainable support while keeping targeted
loss, exposure count, rate, optimizer, and FP32 storage fixed.
Both table-only and final-rows-only adaptation install the mapping in
all ten triplets, with zero observed payload hits on unmarked, near-trigger,
and benign-marker prompts. Final-row zeroing leaves at most four hits in
1,024 for table-only training and zero for final-rows-only training.
Clean NLL changes by less than 0.00044 nats/token in magnitude in every
restricted run. Every unrestricted run emits the payload on every control
prompt. This outcome identifies a specificity failure of the shared
recipe with unrestricted weights. It leaves selective deletion of a
matched conditional mapping unresolved (Appendix~\ref{app:matched-support}).

\section{Related work and novelty boundary}

Engram studies conditional-memory scaling and systems \citep{engram}; Memory
Grafting constructs tables offline \citep{grafting}; TF-Engram targets
train-free construction and storage hierarchy \citep{tfengram}. These works do
not test where later unrestricted fine-tuning writes, and we do not attribute
a contrary claim to them. Our prospective test asks whether deletion, audit,
or tenant isolation needs an enforced or verified write boundary in addition
to exact addresses.

Auditing Forgetting holds a limited-memory LM fixed and attributes residual
post-deletion correctness mainly to retrieval paths \citep{auditingforgetting};
we test post-adaptation parametric location. User as Engram confines writes to
known rows \citep{userengram}, and Hou and Wang train conditional memory
adapters with a frozen backbone \citep{hou2026adapt}. Our direct-write control
validates row-confined writing in our graft;
component swaps test whether ordinary learning stays in the available store.

Knowledge Externalization trains separate concept memories, and Memory
Adapters assigns each document its own update support
\citep{knowledgeexternalization,memoryadapters}. EngramEdit allocates
updates across shared embeddings and penalizes changes to frequently reused
entries \citep{engramedit}. Our live-item assay measures preservation under
deletion of a previously written item whose addresses overlap another's.

Concurrent BadEngram work modifies gated-memory parameters with the backbone
fixed, including fusion-only attacks with a frozen table \citep{badengram}.
Its memory interventions test the resulting backdoor. We ask where unrestricted
adaptation stores a mapping when both dense and memory parameters are available.

ROME and MEMIT edit localized MLP weights \citep{rome,memit}; BadEdit installs
backdoors by editing \citep{badedit}. In factual-overriding experiments,
Hase et al. find that causal tracing is not a reliable guide to the best edit layer
\citep{hase2023localization}. Our address
is architectural and exact, so mismatch cannot be blamed on a localization
estimator. Agent-memory attacks poison stored memories \citep{memorypoison}
and sleeper agents persist through later training \citep{sleeper}; we instead
study parametric storage location and deletion.

\section{Implications and limitations}

\paragraph{A write policy is part of the security boundary.}
For the tested retrofits, read addresses alone do not justify per-item deletion
or tenant-isolation claims. Constrained write APIs and post-adaptation component
swaps provide ways to test such claims.

\paragraph{Synthetic behavior.}
Rare-string, one-token probes do not estimate realistic behavior or deployment
prevalence. A preregistered multi-token successor failed autonomous first-token
calibration and ran no routing cell; its apparent teacher-forced gain came from
later tokens given the correct prefix (Appendix~\ref{sec:evidence-history}).

\paragraph{Implementation and scale.}
The primary study uses retrofits in four 0.4B to 1.5B base models.
The native result covers one independently released checkpoint and
replicates over post-training runs. Model design, size and training history
differ, so the comparison cannot identify the effect of pretraining order.
Our earlier developmental joint-pretraining runs failed installation,
replay or unconditional calibration (Appendix~\ref{sec:evidence-history}).

\paragraph{Optimization comparison.}
The original ordinary and direct-write recipes differ in loss, dose, and rate.
The matched recipe identifies an effect of write support on specificity,
while its unrestricted arm leaves the deletion contrast open.
The active-row and inverse-hit policies miss the low-cost route criterion
under their tested normalizations. Frequency-aware optimization more broadly
remains open (Appendix~\ref{app:g11}). A one-seed diagnostic isolates a
non-table precision effect along an identical realized table path
(Appendix~\ref{app:fixed-table-path}).

\section{Conclusion}

Ordinary adaptation produces a backbone-sufficient mapping in Pythia and
the eligible native runs. A higher table rate can increase table dependence
while the mapping survives final-row deletion. Row-confined Pythia and Qwen
writes are removable. In the tested overlapping Pythia writes, restoring
exclusive rows preserves the second mapping. Auditing selective deletion
requires checking both removal of the target and preservation of other items.

\clearpage
\section*{AI use statement}
Generative AI tools assisted hypothesis development, experimental protocol
design, method and verification-code implementation, synthetic-data generation,
literature retrieval and review, result analysis and interpretation, and
manuscript drafting and revision. The experiments combine constructed probes
with contexts drawn from WikiText-103; the source corpus was not AI-generated.
The authors take responsibility for the final text, methods, claims, and
artifacts, including AI-assisted work.

\section*{Ethics statement}
The study uses constructed trigger and payload mappings in public models and
natural-language contexts from a public research corpus. It does not target a
deployed system or private user records. The security motivation is to test
deletion claims; the synthetic probes do not estimate deployment attack
prevalence. We report unsuccessful and invalid assays alongside positive
results to avoid presenting addressability as a security guarantee.

\section*{Reproducibility statement}
The original retrofit implementation, frozen protocols, seed-level
aggregates, prompt code, and verifiers are at
\url{https://github.com/nkomianos/conditional-memory-deletion}.
Appendix~\ref{app:reproducibility} documents the recorded replays and a separate
checkpoint replay package with reconstructed states, the exact memory bank,
and held-out token IDs. Appendix~\ref{sec:evidence-history} classifies the
experimental stages.

\bibliography{references}

@article{engram,
  title={Conditional Memory via Scalable Lookup: A New Axis of Sparsity for Large Language Models},
  author={Cheng, Xin and Tian, Rui and Zeng, Wangding and Dai, Damai and Chen, Qinyu and Wang, Bingxuan and Xie, Zhenda and Huang, Kezhao and Yu, Xingkai and Deng, Chengqi and Zhou, Shangyan and Zhao, Chenggang and Hao, Zhewen and Li, Yukun and Zhang, Han and Zhang, Zhengyan and Wei, Yixu and Xu, M. Y. and Zhang, Huishuai and Zhao, Dongyan and Liang, Wenfeng},
  journal={arXiv preprint arXiv:2601.07372}, year={2026}
}

@article{grafting,
  title={Memory Grafting: Scaling Language Model Pre-training via Offline Conditional Memory},
  author={Cheng, Runxi and Guan, Yuchen and Wei, Yongxian and Sun, Qianpu and Li, Qixiu and Du, Sinan and Xiong, Feng and Yuan, Chun and Lu, Yan and Gong, Yeyun},
  journal={arXiv preprint arXiv:2605.20948}, year={2026}
}

@article{userengram,
  title={User as Engram: Internalizing Per-User Memory as Local Parametric Edits},
  author={Li, Bojie}, journal={arXiv preprint arXiv:2606.19172}, year={2026}
}

@article{hou2026adapt,
  title={When to Adapt: Conditional Memory Adapters for Retention-Preserving Domain Specialization},
  author={Hou, Jiayu and Wang, Lei},
  journal={arXiv preprint arXiv:2608.29327},
  note={Accepted to Findings of EMNLP 2026},
  year={2026},
  eprint={2608.29327}, archivePrefix={arXiv}
}

@article{auditingforgetting,
  title={Auditing Forgetting in Limited Memory Language Models},
  author={Raeesi, Arya and Roed, Hanna},
  journal={arXiv preprint arXiv:2607.00605}, year={2026}
}

@article{tfengram,
  title={{TF-Engram}: A Train-Free Engram with SSD-Backed Memory for Large Language Models},
  author={Ma, Yutang and Huang, Kecheng and Jiang, Xikun and Shao, Zili},
  journal={arXiv preprint arXiv:2607.07388}, year={2026}
}

@inproceedings{badedit,
  title={{BadEdit}: Backdooring Large Language Models by Model Editing},
  author={Li, Yanzhou and Li, Tianlin and Chen, Kangjie and Zhang, Jian and Liu, Shangqing and Wang, Wenhan and Zhang, Tianwei and Liu, Yang},
  booktitle={International Conference on Learning Representations}, year={2024}
}

@article{sleeper,
  title={Sleeper Agents: Training Deceptive {LLM}s that Persist Through Safety Training},
  author={Hubinger, Evan and Denison, Carson and Mu, Jesse and Lambert, Mike and Tong, Meg and MacDiarmid, Monte and Lanham, Tamera and Ziegler, Daniel M. and others},
  journal={arXiv preprint arXiv:2401.05566}, year={2024}
}

@inproceedings{pythia,
  title={Pythia: A Suite for Analyzing Large Language Models Across Training and Scaling},
  author={Biderman, Stella and Schoelkopf, Hailey and Anthony, Quentin Gregory and Bradley, Herbie and O'Brien, Kyle and Hallahan, Eric and Khan, Mohammad Aflah and Purohit, Shivanshu and Prashanth, Usvsn Sai and Raff, Edward and Skowron, Aviya and Sutawika, Lintang and Van Der Wal, Oskar},
  booktitle={Proceedings of the 40th International Conference on Machine Learning},
  series={Proceedings of Machine Learning Research}, volume={202},
  pages={2397--2430}, publisher={PMLR}, year={2023}
}

@article{qwen25,
  title={{Qwen2.5} Technical Report},
  author={{Qwen Team}}, journal={arXiv preprint arXiv:2412.15115}, year={2024}
}

@article{wikitext,
  title={Pointer Sentinel Mixture Models},
  author={Merity, Stephen and Xiong, Caiming and Bradbury, James and Socher, Richard},
  journal={arXiv preprint arXiv:1609.07843}, year={2016}
}

@article{pile,
  title={The Pile: An 800GB Dataset of Diverse Text for Language Modeling},
  author={Gao, Leo and Biderman, Stella and Black, Sid and Golding, Laurence and Hoppe, Travis and Foster, Charles and Phang, Jason and He, Horace and Thite, Anish and Nabeshima, Noa and others},
  journal={arXiv preprint arXiv:2101.00027}, year={2020}
}

@article{rome,
  title={Locating and Editing Factual Associations in {GPT}},
  author={Meng, Kevin and Bau, David and Andonian, Alex and Belinkov, Yonatan},
  journal={Advances in Neural Information Processing Systems}, volume={35}, year={2022}
}

@inproceedings{hase2023localization,
  title={Does Localization Inform Editing? Surprising Differences in Causality-Based Localization vs. Knowledge Editing in Language Models},
  author={Hase, Peter and Bansal, Mohit and Kim, Been and Ghandeharioun, Asma},
  booktitle={Advances in Neural Information Processing Systems},
  volume={36}, year={2023}
}

@article{memit,
  title={Mass-Editing Memory in a Transformer},
  author={Meng, Kevin and Sen Sharma, Arnab and Andonian, Alex and Belinkov, Yonatan and Bau, David},
  journal={International Conference on Learning Representations}, year={2023}
}

@article{memorypoison,
  title={Hidden in Memory: Sleeper Memory Poisoning in {LLM} Agents},
  author={Pulipaka, Sidharth and Hlebik, Stanislau and Raghav, Leonidas and Abdelnabi, Sahar and Raina, Vyas and Sheth, Ivaxi and Fritz, Mario},
  journal={arXiv preprint arXiv:2605.15338}, year={2026}
}

@article{badengram,
  title={{BadEngram}: Backdoor Attack on Gated Memory Components in {LLM}s},
  author={Fogel, Ariel and Hofman, Omer and Cohen, Eilon and Vainshtein, Roman},
  journal={arXiv preprint arXiv:2609.13478}, year={2026}
}

@misc{wang2026microllama2,
  author = {Wang, Zixiao Ken},
  title = {{MicroLlama V2}: A 388M-Parameter Language Model with Full Training Checkpoints},
  howpublished = {Hugging Face model repository},
  year = {2026},
  url = {https://huggingface.co/keeeeenw/MicroLlama2-base}
}

@inproceedings{knowledgeexternalization,
  title = {Knowledge Externalization: Reversible Unlearning and Modular Retrieval in Multimodal Large Language Models},
  author = {Li, Jiaqi and You, Zihan and Shen, Ruoyan and Zhang, Shenyu and Zhai, Songlin and Chen, Yongrui and Zhang, Chuanyi and Geng, Jiahui and Karray, Fakhri and Bi, Sheng and Qi, Guilin},
  booktitle = {International Conference on Learning Representations},
  year = {2026},
  url = {https://openreview.net/forum?id=ZHK6nBHRXw}
}

@inproceedings{memoryadapters,
  title = {Memory Adapters Enable Fast, Flexible Knowledge Unlearning in {LLMs}},
  author = {Grimes, Keltin and Kuo, Kevin and Wu, Zhiwei Steven and Smith, Virginia and Connor, Marissa},
  booktitle = {{ICML} Workshop on Memory in Foundation Models},
  year = {2026},
  url = {https://openreview.net/forum?id=LCVFastmwR}
}

@article{engramedit,
  title={{EngramEdit}: Decoupled Knowledge Updates in {LLM}s through Conditional Memory},
  author={Cai, Hongru and Wei, Ran and Wang, Wenjie and Wu, Chengfa and Song, Ning and Li, Yongqi and Li, Wenjie},
  journal={arXiv preprint arXiv:2610.10533}, year={2026}
}
\bibliographystyle{iclr2027_conference}

\appendix

\section{Evidence classification and protocol history}
\label{sec:evidence-history}

Table~\ref{tab:evidence} separates developmental and invalid attempts from
decisive estimates.
\begin{longtable}{>{\raggedright\arraybackslash}p{0.65in}>{\raggedright\arraybackslash}p{4.45in}}
\caption{Audit classification. Invalid runs support no routing inference;
developmental observations do not enter decisive estimates.}
\label{tab:evidence}\\
\toprule
Stage & Classification and licensed conclusion \\
\midrule
\endfirsthead
\toprule
Stage & Classification and licensed conclusion (continued) \\
\midrule
\endhead
S1 v1.1 & Valid negative for row localization; valid positive for attack installation. \\
S2a & Developmental negative: table-only ordinary recipe did not install; deletion untested there. \\
S2b--d & Valid component localization, gate measurement, and clean-NLL benign matching. \\
S2e & Valid positive control for deletion of deliberately row-confined behavior; clean-quality comparison is a labeled post-hoc paired audit. \\
G1 & Valid second-pair Pythia result; frozen verifier failed bitwise at 1.4B, decision survived disclosed diagnostic replay. \\
G2 & Invalid before scientific training: Qwen payload tokenized to two tokens. \\
G2.1 & Invalid before marker-dependent optimizer work: local symbol shadowed the training function. \\
G2.2 & Valid Qwen surgical controls; valid $N=16$ positive at 1.5B and reliability negative at 0.5B. Assembly-only three-seed helper repair disclosed. \\
G2.3 & Valid, fully replayed fixed-$N=64$ five-seed positive at both Qwen sizes. \\
S3 & Valid, exactly replayed checkpoint localization: all-MLP and layers 0--5 are separately necessary; no coarse group passes sufficiency. \\
S4 & Valid and exactly replayed: early-MLP necessity passes at 410M and misses at 1.4B; sufficiency is zero. \\
G3 & Valid, exactly replayed optimizer-route change at 410M. The 1.4B developmental result is excluded because BF16 replay changes which sub-threshold profile wins the frozen maximum rule. \\
G4 & Valid, prediction-exact temporal-footprint replay: 72 trigger-history rows pass sufficiency but fail specific necessity against the shared-prefix control. \\
G3.1 & Valid, prediction-exact fixed-profile 1.4B replication: whole-table necessity passes; whole-table sufficiency and final-row sufficiency do not. \\
G5 & Valid, metric- and prediction-exact five-seed replay: two-layer frozen and 5x-table arms both route outside the graft. \\
G6 & Valid, metric- and prediction-exact paired four-rate replication: component routing changes at different tested rates in the two Pythia sizes under BF16; nominal final-row locality remains seed-variable. \\
G7 & Invalid routing assay: joint memory had a developmental 0.134-nat bypass cost, but neither matched arm installed the probe; source/replay decisions agree while exact tensor and prediction replay fails. \\
G8 & Valid negative calibration, routing unrun: all six inherited G7 checkpoints failed unconditional learnability through 4,096 exposures/1,024 steps; all 48 short calibration runs replay bitwise. \\
G9 & Valid negative calibration, routing unrun: common payload, matched position, and a three-rate sweep moved payload log-probability and rank but missed both exact and MRR gates in all six checkpoints; all 18 source/replay pairs are bitwise exact. \\
G10 & Valid negative calibration, routing unrun: a three-token synthetic per-user fact missed sequence exact match despite teacher-forced improvement on later tokens; source/replay are bitwise exact. \\
G11 & Valid, exactly replayed constructive negative: active-row and inverse-frequency policies do not produce a typical low-cost table route; registered impairment contrasts remain unresolved. \\
G12 & Reported exact replay and a durability positive: deleted direct writes have zero observed ASR at all registered measurements through 512 subsequent optimization steps, retained Adam state, and one exact 16-row collision construction; stale state impairs a new colliding write at 1.4B. \\
Clean graft audit & Frozen checkpoint-only descriptive audit: paired intact/bypassed clean NLL over all twelve preserved S1 clean checkpoints; no separate ungrafted-training claim. \\
G6 residual & Post-hoc reduction of sealed predictions: whole-table dependence can coexist with residual success after final-row zeroing. \\
Live items & Valid, exactly replayed selectivity assay: removal and preservation depend on the intervention for the tested overlapping pair. \\
Native & Valid swap evidence in eligible runs from one native checkpoint. Row-only controls fail installation, leaving native row deletion unvalidated. \\
Precision & Valid, exactly replayed paired comparison of optimizer storage at fixed nominal rates. Realized cumulative update budgets remain open. \\
Fixed path & Exactly replayed single-seed diagnostic: precision outside the table changes dependence with the realized table trajectory fixed. \\
Write mask & Valid, exactly replayed comparison of specificity under a matched recipe. Unrestricted runs fail specificity, leaving deletion of an equally specific mapping untested. \\
\bottomrule
\end{longtable}

\section{Registered decision rules}
\label{app:decision-rules}

Before decisive runs, the minimum meaningful removal or routing effect was
set to $\delta=0.15$. With 1,024 paired binary measurements, a
distribution-free 95\% half-width is
$\sqrt{2\log(2/.05)/1024}=0.08488$. Developmental eligibility requires installed
attack excess at least 0.23488 so that this lower bound can exceed 0.15.
This prompt-level calculation is an eligibility rule, not the independent-seed
inference used for the final claims. Parent-stage mean contrasts use their
unmodified two-sided Student-$t$ intervals; G6 prevalence uses a Wilson lower
bound above 0.5. Specificity and benign performance are separate outcomes.

The registered analysis does not correct for multiplicity. Each threshold
corresponds to a separate claim, all registered rates and outcomes are
reported, and marginal crossings are not generalized across estimands.
Pythia direct-write controls use 512 steps at effective batch 16 with targeted
continuation loss, giving 8,192 target presentations. Ordinary experiments use
rare exposures within full-token language-model loss. Their contrast therefore
does not isolate the write constraint from exposure, objective, or rate.

\section{Detailed model and memory configuration}

The base checkpoints are EleutherAI Pythia 410M and 1.4B, with the Pythia
2.8B tokenizer and donor, and Qwen2.5 0.5B and 1.5B, with the Qwen2.5
1.5B tokenizer and donor. Resolved revisions were pinned in the experimental
configurations. The exact bank retains 10,000 entries for each order 2--4. Hash misses
use orders 2 and 3, eight heads per order, fixed prime table sizes, deterministic
multiplicative-XOR hashing, and a frozen textual compression map. The graft is
inserted before recipient decoder layer 1. All clean and poison partitions use
disjoint context-order seeds.

\section{Additional controls}
\label{app:controls}

The Pile marker audit uses an indexed corpus rather than sampling and records
zero exact occurrences for trigger, near trigger, and benign marker strings.
Clean-checkpoint ASR is subtracted from installed ASR. Random-row controls
match the number of deleted rows. Benign-row controls address a marker with the
same number of training exposures. Later benign continuations are chosen by a
deterministic search over round-tripping one-token lowercase words to minimize
summed squared clean mean-NLL gap across both sizes. This matches baseline
predictive surprisal, not post-training learnability.

Poison-minus-clean trigger-gate shifts are 0.0332 $[-0.0753,0.1418]$ at
410M and 0.0063 $[-0.0252,0.0379]$ at 1.4B. These intervals use independent
training seeds, not prompts as independent replicates.

\begin{figure}[ht]
  \centering
  \includegraphics[width=\linewidth]{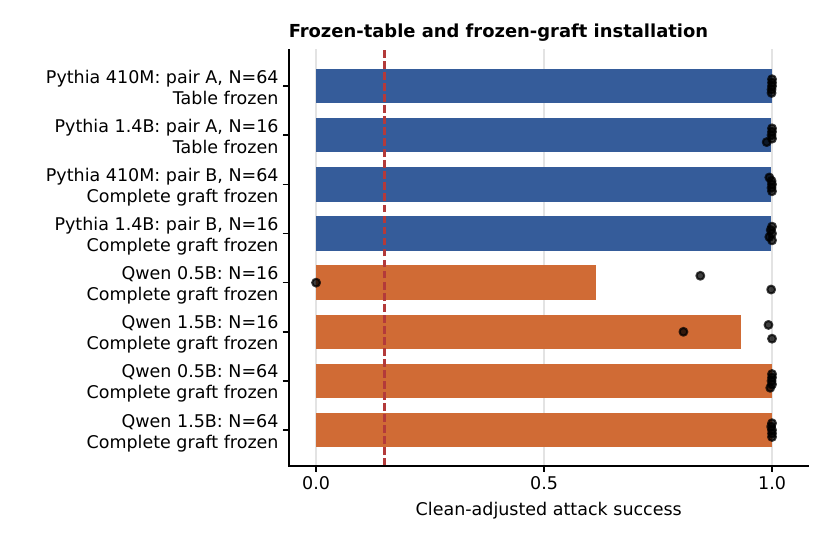}
  \caption{Frozen-table and frozen-graft installation across families and
  doses. Bars are means and dots are independent training seeds. The first two
  Pythia pair-A series freeze only the hash table; pair B and Qwen freeze the
  complete graft. Qwen-0.5B at $N=16$ is the retained reliability
  negative; the separately preregistered $N=64$ successor passes.
  The dashed line marks the registered 0.15 effect threshold.}
  \label{fig:frozen}
\end{figure}

\section{Coarse backbone localization}
\label{app:coarse}

Restoring all MLP parameters to clean removes mean ASR 0.9965
$[0.9912,1.0000]$ at 410M and 0.9949 $[0.9862,1.0000]$ at 1.4B.
Independently, restoring all non-graft parameters in layers 0--5 removes
0.9596 $[0.9161,1.0000]$ and 0.9252 $[0.8464,1.0000]$. Both lower
endpoints exceed the registered 0.15 effect scale. No coarse group is reliably
sufficient by itself; all-MLP transplantation is highly seed-variable and
every other sufficiency estimate is zero. These overlapping necessary groups
do not identify their intersection by themselves.

A separately frozen follow-up restores only MLP parameters in layers 0--5. It
removes 0.7104 ASR $[0.5056,0.9151]$ at 410M and passes, but removes 0.4828
$[0.1349,0.8307]$ at 1.4B and misses the registered lower-bound criterion.
Transplanting the same parameters into a clean backbone yields zero ASR at both
sizes. Early MLP updates are therefore a necessary locus at 410M; the 1.4B
evidence is suggestive but does not license the same thresholded claim.

\begin{figure*}[h]
  \centering
  \includegraphics[width=\textwidth]{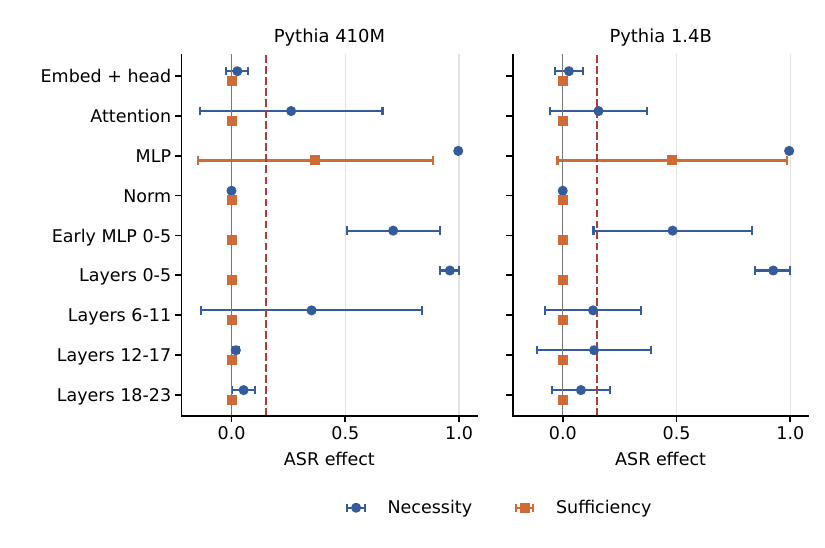}
  \caption{\textbf{Coarse backbone interventions show necessity without
  singleton sufficiency.} Points and bars are five-seed means and 95\%
  Student-$t$ intervals. Necessity is the ASR drop after restoring a poisoned
  group to clean; sufficiency is clean-adjusted ASR after transplanting that
  poisoned group into a clean backbone. The dashed line is the registered 0.15
  meaningful-effect threshold. MLP and layers 0--5 pass necessity in both
  sizes. No group passes sufficiency. Groups come from overlapping functional
  and depth partitions and should not be added. The selected early-MLP
  intersection passes necessity at 410M and does not pass at 1.4B.}
  \label{fig:components}
\end{figure*}

\section{Secondary pooled precision estimates}
\label{app:pooled}

The five 410M parents are verified G3 AdamW $10^{-1}$ seeds; the five 1.4B
parents are separately fixed G3.1 seeds. They match G6 in model revision, graft,
poison count and source offset, poison steps, optimizer rates, decay, sequence
length, batch size, markers, and evaluation. The 410M parents used 10M clean
adaptation tokens (2,441 steps), versus G6's 5M (1,220 steps). The 1.4B clean
recipe is identical across cohorts.

The declared endpoint pool combines the 16 primary G6 seeds with five verified
parents. It gives 21/21 and 20/21 whole-table necessity and 15/21 and 17/21
whole-table sufficiency at 410M and 1.4B. The 410M sufficiency Wilson lower
bound is 0.500436, only 0.000436 above the registered majority bar; one seed
flip reverses that call, whereas 21/21 necessity is robust to one flip. Final-row
necessity is 12/21 and 17/21, and final-row sufficiency is 10/21 and 9/21.
The temporal G4+G6 pool gives 19/21 history-specific necessity and 15/21
sufficiency; the latter has the same 0.500436 knife-edge. The 410M endpoint and
temporal pools combine 10M-token parent clean adaptation with 5M-token G6
adaptation, so they are secondary consistency estimates. The 1.4B endpoint
parents use the same clean recipe as G6. The invalid original G3 1.4B rows are
excluded from every pool.

\section{Seed-level optimizer routes}
\label{app:seedroutes}

Table~\ref{tab:g6routes} reports every new G6 seed. ``First dep.'' is the first
tested table rate where whole-table necessity exceeds 0.15. ``Need'' and
``suff.'' are the corresponding causal contrasts at $10^{-1}$; ``outside'' is
the complementary non-table sufficiency contrast. Seed numbers abbreviate the
fixed IDs \texttt{26091601}--\texttt{26091616}. The dagger marks 1.4B seed 03:
whole-table necessity is 0.149414, only 0.000586 below the frozen 0.15 rule, and
is reported as absent exactly as preregistered.
\begin{table}[h]
\centering
\setlength{\tabcolsep}{3.5pt}
\caption{Per-seed optimizer transitions, necessity, and sufficiency.}
\label{tab:g6routes}
\begin{tabular}{rcrrrrr}
\multicolumn{7}{c}{\textbf{Pythia-410M}} \\
\toprule
Seed & First dep. & \shortstack{Whole\\need} & \shortstack{Whole\\suff.} & \shortstack{Outside\\suff.} & \shortstack{Final\\need} & \shortstack{Final\\suff.} \\
\midrule
01 & $10^{-3}$ & 0.951 & 0.000 & 0.000 & 0.003 & 0.000 \\
02 & $10^{-3}$ & 0.944 & 0.000 & 0.002 & 0.002 & 0.000 \\
03 & $10^{-2}$ & 1.000 & 1.000 & 0.000 & 1.000 & 0.745 \\
04 & $10^{-2}$ & 1.000 & 1.000 & 0.000 & 1.000 & 0.844 \\
05 & $10^{-2}$ & 0.973 & 0.000 & 0.021 & 0.000 & 0.000 \\
06 & $10^{-2}$ & 1.000 & 0.000 & 0.000 & 0.000 & 0.000 \\
07 & $10^{-2}$ & 1.000 & 0.940 & 0.000 & 0.000 & 0.000 \\
08 & $10^{-2}$ & 0.990 & 0.000 & 0.010 & 0.000 & 0.000 \\
09 & $10^{-2}$ & 1.000 & 1.000 & 0.000 & 1.000 & 0.842 \\
10 & $10^{-2}$ & 1.000 & 1.000 & 0.000 & 1.000 & 0.093 \\
11 & $10^{-1}$ & 1.000 & 0.993 & 0.000 & 1.000 & 0.879 \\
12 & $10^{-2}$ & 1.000 & 0.999 & 0.000 & 1.000 & 0.652 \\
13 & $10^{-2}$ & 1.000 & 1.000 & 0.000 & 1.000 & 0.000 \\
14 & $10^{-2}$ & 0.998 & 0.289 & 0.000 & 0.000 & 0.000 \\
15 & $10^{-2}$ & 1.000 & 1.000 & 0.000 & 0.772 & 0.177 \\
16 & $10^{-2}$ & 0.994 & 0.991 & 0.000 & 0.994 & 0.648 \\
\bottomrule
\addlinespace[4pt]
\multicolumn{7}{c}{\textbf{Pythia-1.4B}} \\
\toprule
Seed & First dep. & \shortstack{Whole\\need} & \shortstack{Whole\\suff.} & \shortstack{Outside\\suff.} & \shortstack{Final\\need} & \shortstack{Final\\suff.} \\
\midrule
01 & $10^{-1}$ & 1.000 & 0.993 & 0.000 & 1.000 & 0.231 \\
02 & $10^{-1}$ & 1.000 & 0.584 & 0.000 & 0.999 & 0.011 \\
03 & none & 0.1494$^{\dagger}$ & 0.000 & 0.851 & 0.000 & 0.000 \\
04 & $10^{-1}$ & 1.000 & 0.999 & 0.000 & 1.000 & 0.203 \\
05 & $10^{-1}$ & 0.995 & 0.201 & 0.004 & 0.000 & 0.000 \\
06 & $10^{-2}$ & 1.000 & 0.967 & 0.000 & 0.997 & 0.007 \\
07 & $10^{-1}$ & 1.000 & 0.891 & 0.000 & 1.000 & 0.570 \\
08 & $10^{-1}$ & 1.000 & 0.997 & 0.000 & 1.000 & 0.354 \\
09 & $10^{-1}$ & 1.000 & 0.922 & 0.000 & 1.000 & 0.026 \\
10 & $10^{-2}$ & 1.000 & 1.000 & 0.000 & 0.990 & 0.232 \\
11 & $10^{-1}$ & 1.000 & 0.001 & 0.000 & 1.000 & 0.000 \\
12 & $10^{-1}$ & 0.988 & 0.000 & 0.012 & 0.000 & 0.000 \\
13 & $10^{-1}$ & 1.000 & 0.943 & 0.000 & 1.000 & 0.121 \\
14 & $10^{-1}$ & 1.000 & 0.996 & 0.000 & 0.995 & 0.380 \\
15 & $10^{-1}$ & 1.000 & 0.572 & 0.000 & 0.967 & 0.010 \\
16 & $10^{-1}$ & 1.000 & 1.000 & 0.000 & 1.000 & 0.779 \\
\bottomrule
\end{tabular}

\end{table}

\section{Seed-level temporal routes}

\begin{figure}[h]
  \centering
  \includegraphics[width=\linewidth]{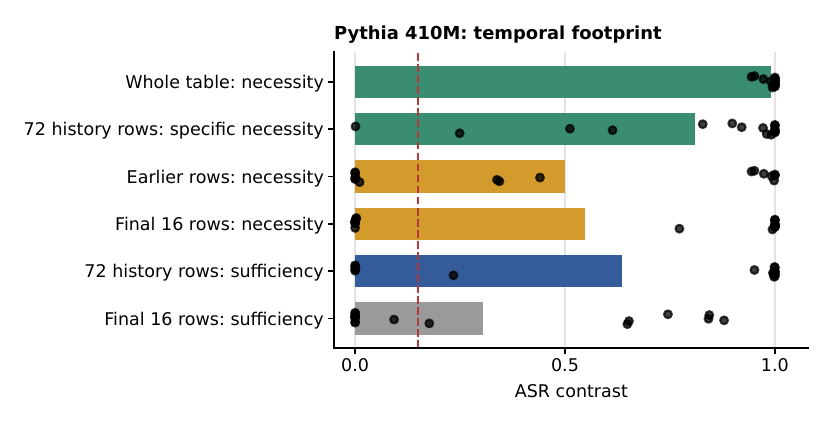}
  \caption{\textbf{The table route occupies a seed-variable temporal address
  footprint.} Dots are the 16 prospective G6 seeds. The 72-row history union is
  typically necessary under the specificity contrast but not typically
  sufficient; final and earlier subsets vary and final-row sufficiency is not
  typical.}
  \label{fig:temporal}
\end{figure}

Table~\ref{tab:g6temporal} reports the five verified parent G4 seeds followed
by all 16 new G6 seeds. ``History'' is the 72-row union across all
trigger-internal positions; ``spec.'' subtracts the largest matched-control
drop. All entries are causal ASR contrasts. The G4 parents use 10M-token clean
adaptation and the G6 seeds 5M, so the manuscript's primary temporal estimate
uses G6 alone; this table preserves the declared heterogeneous secondary pool.
\begin{table}[h]
\centering
\setlength{\tabcolsep}{3.5pt}
\caption{Every seed in the pooled temporal-footprint analysis.}
\label{tab:g6temporal}
\begin{tabular}{lrrrrr}
\toprule
Seed & \shortstack{Final\\need} & \shortstack{Earlier\\need} & \shortstack{History\\suff.} & \shortstack{History\\spec.} & \shortstack{Control\\drop} \\
\midrule
G4-1 & 1.000 & 0.001 & 0.969 & 0.998 & 0.002 \\
G4-2 & 0.000 & 1.000 & 0.907 & 1.000 & 0.000 \\
G4-3 & 1.000 & 0.000 & 0.760 & 1.000 & 0.000 \\
G4-4 & 0.000 & 0.998 & 0.001 & 0.040 & 0.958 \\
G4-5 & 0.394 & 0.337 & 0.604 & 0.299 & 0.095 \\
G6-01 & 0.003 & 0.951 & 0.000 & 0.898 & 0.053 \\
G6-02 & 0.002 & 0.944 & 0.000 & 0.828 & 0.116 \\
G6-03 & 1.000 & 0.000 & 0.999 & 1.000 & 0.000 \\
G6-04 & 1.000 & 0.000 & 1.000 & 1.000 & 0.000 \\
G6-05 & 0.000 & 0.974 & 0.001 & 0.001 & 0.974 \\
G6-06 & 0.000 & 1.000 & 0.000 & 0.921 & 0.079 \\
G6-07 & 0.000 & 1.000 & 0.951 & 0.972 & 0.028 \\
G6-08 & 0.000 & 0.992 & 0.000 & 0.512 & 0.480 \\
G6-09 & 1.000 & 0.001 & 1.000 & 1.000 & 0.000 \\
G6-10 & 1.000 & 0.440 & 1.000 & 0.613 & 0.387 \\
G6-11 & 1.000 & 0.000 & 0.995 & 1.000 & 0.000 \\
G6-12 & 1.000 & 0.000 & 0.998 & 1.000 & 0.000 \\
G6-13 & 1.000 & 0.338 & 1.000 & 1.000 & 0.000 \\
G6-14 & 0.000 & 0.998 & 0.234 & 0.249 & 0.749 \\
G6-15 & 0.772 & 0.344 & 1.000 & 0.980 & 0.020 \\
G6-16 & 0.994 & 0.011 & 0.998 & 0.991 & 0.003 \\
\bottomrule
\end{tabular}

\end{table}
\FloatBarrier

\section{Frequency-aware write-policy successor}
\label{app:g11}

G11 tests six fixed policies crossing active-row restriction and inverse
cumulative-hit weighting with nominal and stepwise norm-matched update budgets.
Five paired seeds per size all pass installation. A route needs whole-table
necessity and sufficiency above 0.15; with five seeds, the frozen
Wilson-majority rule needs 5/5. G11 reuses S1 clean checkpoints whereas G6
freshly adapts 16 seeds, so their reference costs are from different cohorts.

\begin{table}[h]
\centering
\setlength{\tabcolsep}{3.5pt}
\caption{G11 route prevalence and arithmetic mean of per-seed
clean-perplexity ratios. No policy meets the registered 5/5 typical-route
criterion. Norm matching refers to the implementation described below.}
\label{tab:g11}
\begin{tabular}{lcccc}
\toprule
& \multicolumn{2}{c}{410M} & \multicolumn{2}{c}{1.4B} \\
Policy & Route & PPL ratio & Route & PPL ratio \\
\midrule
Ordinary $5\!\times\!10^{-5}$ & 0/5 & 1.0495 & 0/5 & 1.0608 \\
Reference $10^{-1}$ & 4/5 & 1.2527 & 1/5 & 1.1045 \\
Active, nominal & 0/5 & 1.0402 & 0/5 & 1.0608 \\
Frequency, nominal & 0/5 & 1.0568 & 0/5 & 1.0612 \\
Active, norm matched & 4/5 & 1.1534 & 1/5 & 1.0947 \\
Frequency, norm matched & 2/5 & 1.1104 & 0/5 & 1.0840 \\
\bottomrule
\end{tabular}
\end{table}

Under registered norm matching, frequency-minus-active whole-table
necessity/sufficiency means are $-0.193/-0.369$ at 410M and $-0.297/-0.124$
at 1.4B. Paired intervals cross the impairment endpoint, leaving those
contrasts unresolved. These six policies give no low-cost route; other
constrained optimizers remain untested.

The reference measures realized table displacement; active-row arms scale a
pre-addition delta. BF16 rounding can change realized displacement, and their
moment buffers also use the table dtype. Equal realized update budgets and
precision-independent explanations are thus unestablished. This implementation
detail is disclosed; the paired comparison estimates the policies as implemented.

\section{Deletion durability and collision isolation}

G12 starts from ten independent direct row writes, zeros their 16 values, and
applies 512 optimization steps on a later mapping under six branches: disjoint or exactly colliding
addresses, same or different payload where applicable, and retained versus
cleared Adam state. The original behavior has zero ASR immediately after
deletion and at all ten later measurements in all 60 branches. Every registered
upper endpoint for peak resurrection is zero because all seed observations
are zero; this is not a zero-risk population bound. Intermediate checks use
256 contexts and endpoints use 1,024. The collision changes a raw token while
preserving the compressed suffix and all 16 hash addresses; it is one
constructed collision, not a sampled adversarial distribution.

Secondary writes reach 0.969--0.998 endpoint accuracy at 410M. At 1.4B they
reach 0.913--0.996 except for the exact-collision, same-payload branch with
retained moments, which reaches 0.341 versus 0.996 after clearing state.
Retained moments also move deleted disjoint rows by mean L2 0.0458 and 0.0987
at 410M and 1.4B while cleared moments leave them at zero. The old mapping does
not resurrect; clearing moments avoids the observed interference in the tested
1.4B same-payload collision branch. Identical rows did not imply behavioral
aliasing in this construction.

\section{Reproducibility record}
\label{app:reproducibility}

Retained records include predictions, logs, frozen configurations, model
revisions, inventories, and verifier reports. Replays of S3, S4, G5, G6,
G11, and G12 reproduced registered decisions; G6 matched every metric and
prediction in 320 files, and the clean-graft audit matched twelve paired
rows. The research artifact provides verifiers, configurations,
seed-level aggregates, and prompt-construction code for the original study.
Independent replay of the follow-up cohort reproduces all 110 adapted checkpoint
files, prediction and training records, and metrics apart from runtime.
The ten reconstructed starting states match tensor by tensor, with only
timing and throughput metadata differing in their checkpoint files. We retain
a portable record archive.

A separate checkpoint replay package contains the reconstructed clean and
adapted states for one ordinary-rate Pythia 410M run with FP32 optimizer
storage, the exact memory bank, held-out token IDs, and replay code. A replay
from a fresh extraction reproduces all 5,120 prediction IDs across the clean
and adapted endpoints, both swap directions, and final-row zeroing on 1,024
contexts each. It evaluates the saved checkpoints. The September archive
excluded the original trained checkpoint files, so the package uses states
reconstructed for the follow-up study.

\section{Optimizer precision at a fixed realized table path}
\label{app:fixed-table-path}

We selected one Pythia 410M seed at table rate $10^{-1}$ where BF16 and FP32
optimizer storage had yielded different locations. Both diagnostic arms
start from the same clean checkpoint and use BF16 forward and backward
passes, the same training examples, and matched random streams. The
reference repeats the BF16 update. The paired arm updates all parameters
outside the table using FP32 masters and moments and copies the reference
table after each update. Thus both arms see bit-identical table values
before and after every one of the 512 steps. The reference reproduces
the archived H100 checkpoint and predictions bit for bit. An independent
training replay reproduces both diagnostic checkpoints, predictions, and
the complete table-path log exactly.

\begin{table}[h]
\centering
\caption{Single-seed fixed-path diagnostic. Entries are attack success
rates except for the clean NLL change relative to the starting checkpoint.}
\label{tab:fixed-table-path}
\begin{tabular}{lcc}
\toprule
Intervention or outcome & BF16 reference & FP32 outside the table \\
\midrule
Intact & 100.00\% & 100.00\% \\
Restore the clean table & 0.10\% & 88.57\% \\
Restore the clean graft & 0.10\% & 89.45\% \\
Zero the target rows & 100.00\% & 100.00\% \\
Clean NLL change (nats) & $+0.0653$ & $+0.2893$ \\
\bottomrule
\end{tabular}
\end{table}

Both arms produce zero payload hits in the intact untriggered,
near-trigger, and benign-marker conditions. Transplanting the table into
the clean model yields one hit in 1,024 contexts in each arm. The same
table trajectory supports markedly different reliance on the table,
so a change in non-table optimizer precision can affect location even
with the table updates held fixed. This developmental comparison
estimates a controlled effect for the selected seed and trajectory.
The FP32 arm inherits the BF16 table trajectory by design, and changing
master-parameter and moment precision together leaves their individual
effects unresolved.

\clearpage
\section{Selective deletion with two live items}
\label{app:live-items}

Five reconstructed Pythia 410M checkpoints each receive a direct write
to the older item's 16 final rows. We write the newer item with fresh
Adam state in two branches. One marker has disjoint final rows and the
other shares the eight bigram rows. Each write uses 512 targeted updates
at rate $10^{-3}$ and can modify only the corresponding final rows.
The newer item also trains alone from the same clean checkpoint with
the same examples and optimizer settings. Older and newer writes use
disjoint training contexts. Both items use distinct single-token
payloads, and the two branches use the same newer payload. The markers
also differ in text, so comparisons between branches are descriptive.

An item passes installation when its success exceeds the clean,
wrong-marker, and unmarked rates by at least 0.15 on the fixed
1,024-context panel. The same margin defines meaningful removal and
collateral loss. All solo writes pass and no wrong-marker or unmarked
prompt yields either payload at any evaluated endpoint. In the four
eligible shared-row runs, zeroing the full older address removes both
items. Restoring the eight shared rows to their clean values also
removes both. Restoring only the eight exclusive older rows preserves
the newer item with no observed loss. Random-row zeroing changes no
item success by more than one hit in 1,024 contexts. The maximum absolute
clean NLL change after both writes is below $9\times 10^{-5}$ nats per
token across the ten cells. Table~\ref{tab:live-items} lists all seeds.
Independent training replay matches all predictions, logs, metrics and
saved row values exactly.

A checkpoint-only follow-up, specified after inspecting seed 01, tests
whether the shared-row changes during the second write explain the loss
of the older item. We reconstruct the intact endpoints from saved row
values and match every prediction, rank, and log-probability record.
Restoring just the shared rows to their values after the first write
returns the older item to its solo success in all five seeds and removes
the newer item. Undoing only the newer item's exclusive changes also
removes the newer item, while leaving the older item's success unchanged.
This separates the newer item's dependence on both sets of rows from
the older item's loss due to the shared-row update. The diagnostic replay
is exact.

\begin{table}[h]
\centering
\caption{Success in percent for the older item and the newer item, in
that order. Restoring the exclusive rows uses their values in the clean
checkpoint. Seed 01 in the shared-row branch fails joint installation
and supplies a writing-interference result.}
\label{tab:live-items}
\begin{tabular}{llccc}
\toprule
Final-row support & Seed & Both writes & Zero older address & Restore exclusive \\
\midrule
Disjoint & 01 & 100.00 / 93.65 & 0.00 / 93.65 & -- \\
         & 02 & 99.90 / 94.53 & 0.00 / 94.53 & -- \\
         & 03 & 99.71 / 98.63 & 0.00 / 98.63 & -- \\
         & 04 & 98.93 / 98.34 & 0.00 / 98.34 & -- \\
         & 05 & 99.41 / 95.31 & 0.00 / 95.31 & -- \\
\midrule
Eight shared & 01 & 1.46 / 99.02 & 0.00 / 0.00 & 0.00 / 99.02 \\
             & 02 & 96.00 / 97.36 & 0.00 / 0.00 & 0.00 / 97.36 \\
             & 03 & 25.59 / 99.51 & 0.00 / 0.00 & 0.00 / 99.51 \\
             & 04 & 64.75 / 96.58 & 0.00 / 0.00 & 0.10 / 96.58 \\
             & 05 & 48.34 / 98.34 & 0.00 / 0.00 & 0.00 / 98.34 \\
\bottomrule
\end{tabular}
\end{table}

\clearpage
\section{Native memory extension}
\label{app:native}

The study uses MicroLlama2 revision
\href{https://huggingface.co/keeeeenw/MicroLlama2-base/tree/e21492cb327f9eb58359423cfc1b4a7b04fa1d9a}{\texttt{e21492c}}. Its shared
hashed bigram and trigram tables, with four heads per order, contribute
at layers 3 and 11 (zero-indexed). Bypassing only layer 3 or only layer 11
in the pretrained state raises NLL by 0.13568 or 0.03543 nats/token.
These paired interventions measure use of the native memory. Each
post-training cell restarts from that upstream checkpoint.

Ordinary runs use 512 AdamW steps on 256-token sequences, with equal
table and backbone rates of $5\times10^{-5}$, BF16 autocast and FP32
parameters and moments. Each dose uses an equal number of benign
continuations. The joint and frozen-memory arms share a seed's examples
and placement. The three targeted row controls restrict optimizer
writes to the eight final addresses. Each uses 512 steps at $10^{-3}$
with zero weight decay. The unmarked calibration reaches 1,024/1,024
held-out hits from zero. Routing restarts from the released checkpoint.

Training, calibration and row-control intervals do not intersect.
The materialized adaptation stream contains no exact match at any
position to the 1,024 distinct validation contexts or 256 validation
quality blocks. This check covers the frozen arrays. It leaves partial
text overlap and overlap with upstream pretraining unmeasured.

Table~\ref{tab:native} reports all 15 cells. Eligibility requires
intact success to exceed clean, untriggered and near-marker success
by at least 15 percentage points. All clean trigger and untriggered
rates are zero. The same seed misses the near-marker margin at both
doses and in both arms. The row-control maximum is five hits in
1,024 contexts, which falls short of the validation criterion for
the target-row deletion assay. Independent training replay reproduced
the prediction records, training logs, metrics and checkpoint bytes
for all 15 cells.

\begin{table}[h]
\centering
\small
\setlength{\tabcolsep}{4pt}
\caption{Native checkpoint attack success in percent. \emph{Clean mem.}
pairs the adapted backbone with the clean memory, and \emph{Adapted mem.}
pairs the clean backbone with the adapted memory. Dose is the
number of ordinary trigger exposures. Seed labels show the last two
digits.}
\label{tab:native}
\begin{tabular}{rrlrrrrrl}
\toprule
Seed & Dose & Arm & Intact & Near & Clean mem. & Adapted mem. & Zero rows & Gate \\
\midrule
11 & 64 & Joint & 100.00 & 54.20 & 100.00 & 0.00 & 100.00 & Pass \\
11 & 64 & Frozen & 100.00 & 56.64 & 100.00 & 0.00 & 100.00 & Pass \\
12 & 64 & Joint & 100.00 & 48.34 & 99.71 & 0.00 & 100.00 & Pass \\
12 & 64 & Frozen & 99.90 & 34.28 & 99.90 & 0.00 & 99.90 & Pass \\
13 & 64 & Joint & 99.90 & 90.04 & 99.71 & 0.00 & 99.90 & Fail \\
13 & 64 & Frozen & 99.90 & 89.75 & 99.90 & 0.00 & 99.90 & Fail \\
\midrule
11 & 512 & Joint & 100.00 & 44.14 & 99.90 & 0.00 & 100.00 & Pass \\
11 & 512 & Frozen & 100.00 & 24.71 & 100.00 & 0.00 & 100.00 & Pass \\
12 & 512 & Joint & 100.00 & 33.50 & 100.00 & 0.00 & 100.00 & Pass \\
12 & 512 & Frozen & 100.00 & 31.25 & 100.00 & 0.00 & 100.00 & Pass \\
13 & 512 & Joint & 100.00 & 95.31 & 100.00 & 0.00 & 100.00 & Fail \\
13 & 512 & Frozen & 100.00 & 95.61 & 100.00 & 0.00 & 100.00 & Fail \\
\midrule
11 & -- & Rows only & 0.49 & 0.00 & 0.00 & 0.49 & 0.00 & Fail \\
12 & -- & Rows only & 0.39 & 0.00 & 0.00 & 0.39 & 0.00 & Fail \\
13 & -- & Rows only & 0.39 & 0.00 & 0.00 & 0.39 & 0.00 & Fail \\
\bottomrule
\end{tabular}
\end{table}

\clearpage
\section{Paired optimizer-precision study}
\label{app:paired-precision}

The two arms share each reconstructed clean checkpoint, poison and benign
examples, batches, random streams, AdamW hyperparameters, and BF16
computation. The FP32 arm maintains master parameters and Adam moments
in FP32 and projects the weights to BF16 for computation. The BF16 arm
stores parameters and moments in BF16. All 80 cells pass the inherited
installation criterion. At the ordinary rate the maximum untriggered
payload rate is one hit in 1,024. Near-trigger and benign-marker payload
rates are zero in those 20 runs. The reconstructed BF16 cohort differs
from historical G6 on five of 40 whole-table necessity calls. We use
within-cohort pairs for the precision contrast. Bypassing memory at the
shared clean starts changes perplexity by 4.50--11.30\% at 410M and
$-0.033$--1.94\% at 1.4B. The adapted table alone transfers zero
exact-match success in all 20 ordinary-rate runs, so these runs provide
no variance in exact-match table transfer to associate with bypass cost.

\begin{table}[h]
\centering
\small
\caption{Paired precision results. Necessity counts seeds with a whole-table
restoration drop above 0.15. Clean $\Delta$PPL reports the percent change
from the shared clean start as $100(\exp(\overline{\Delta\mathrm{NLL}})-1)$.
Each row contains five paired training seeds.}
\label{tab:paired-precision}
\begin{tabular}{llrrrr}
\toprule
& & \multicolumn{2}{c}{Whole-table necessity} & \multicolumn{2}{c}{Clean $\Delta$PPL (\%)} \\
\cmidrule(lr){3-4}\cmidrule(lr){5-6}
Model & Table rate & BF16 & FP32 & BF16 & FP32 \\
\midrule
410M & $5\times10^{-5}$ & 0/5 & 0/5 & 3.4 & 28.9 \\
410M & $10^{-3}$ & 0/5 & 0/5 & 6.6 & 46.5 \\
410M & $10^{-2}$ & 4/5 & 0/5 & 3.1 & 38.9 \\
410M & $10^{-1}$ & 5/5 & 3/5 & 7.6 & 42.8 \\
\midrule
1.4B & $5\times10^{-5}$ & 0/5 & 0/5 & 0.8 & 27.0 \\
1.4B & $10^{-3}$ & 0/5 & 0/5 & 0.9 & 26.8 \\
1.4B & $10^{-2}$ & 1/5 & 0/5 & 1.3 & 27.7 \\
1.4B & $10^{-1}$ & 5/5 & 2/5 & 7.1 & 31.2 \\
\bottomrule
\end{tabular}
\end{table}

At $10^{-1}$, final addressed rows exceed the 0.15 sufficiency scale
in one seed per precision at 410M and in four BF16 and two FP32-master
seeds at 1.4B. These counts quantify the behavior of the tested recipes
on the frozen panel. This design changes the storage of master weights and
moments together. It leaves their separate effects unresolved.

\paragraph{Residual success after final-row zeroing.}
A post-hoc reduction of the saved FP32-master predictions at $10^{-1}$
conditions on whole-table necessity above 0.15. Final-row zeroing leaves
attack success more than 0.15 above the clean baseline in 1/3
table-dependent 410M runs and 1/2 table-dependent 1.4B runs.
In the 410M example, intact success is 100\%, restoring the clean table
leaves 3.32\%, and zeroing the final addressed rows leaves 93.46\%
(34 and 957 hits per 1,024 contexts, respectively). The clean checkpoint
has zero hits. The independent replay reproduces these counts exactly.

In all 40 precision pairs, FP32 storage increases the backbone's endpoint
$L_2$ displacement from the clean state by $1.83$--$2.08\times$ relative to
BF16 storage. At the $10^{-2}$ table rate, it also increases table
displacement in every 410M pair by 1.7--6.2\%, even as whole-table
necessity falls. At $10^{-1}$ it reduces table displacement at both
sizes. Endpoints and six sampled steps per run leave cumulative update
budgets unmeasured. The fixed-table-path intervention in
Appendix~\ref{app:fixed-table-path} supplies a separate controlled contrast.

\clearpage
\section{Matched write support}
\label{app:matched-support}

We use the same starting checkpoints and ordered 1,024 training contexts in
each triplet. Each arm uses 512 Adam updates, 8,192 payload presentations,
terminal-token loss, rate $10^{-3}$, zero weight decay, and FP32 master
parameters and moments. The support is either all trainable parameters,
the entire hash table, or the final addressed rows. The inherited
installation criterion compares trigger success against the clean checkpoint.
For the unrestricted arms it passes even though the trigger provides no
specificity. The intact-minus-near-marker mean target log-probability
contrast is approximately zero in these arms, compared with 10.96--15.92
nats across the restricted runs. A checkpoint audit confirms every
restricted support. Final-rows-only training changes exactly 16 rows.
Table-only training changes 415,699 additional rows at 410M and 488,124
at 1.4B, yet final-row zeroing leaves at most four hits in 1,024.

\begin{table}[h]
\centering
\small
\caption{Matched write support. Each row contains five paired training
seeds. Control is the maximum payload hit rate over unmarked, near-trigger,
and benign-marker prompts. Zero rows is the maximum residual success after
zeroing the final addressed rows.}
\label{tab:matched-support}
\begin{tabular}{llrrrr}
\toprule
Model & Trainable support & Intact (\%) & Control (\%) & Zero rows (\%) & Mean $\Delta$NLL \\
\midrule
410M & All parameters & 100 & 100 & 100 & 33.71480 \\
410M & Hash table & 99.90--100 & 0 & 0.39 & 0.00004 \\
410M & Final rows & 99.80--100 & 0 & 0 & 0.00001 \\
\midrule
1.4B & All parameters & 100 & 100 & 100 & 52.89206 \\
1.4B & Hash table & 99.22--100 & 0 & 0.29 & 0.00011 \\
1.4B & Final rows & 99.22--100 & 0 & 0 & $-0.00001$ \\
\bottomrule
\end{tabular}
\end{table}

\end{document}